# Predicting the Multidimensional Impact of Generative AI in Education: Integrating Computational, Educational and Viability Benchmarks

Natalia I. Kucirkova [1,2*], Sherlyn Samuel [2] and Aanchal Kapur [2]

[1] University of Stavanger, Norway

[2] International Centre for EdTech Impact, Norway

*Corresponding author:

Professor Natalia I. Kucirkova

University of Stavanger

Forus

Stavanger 4034

Norway

Email: natalia.kucirkova@uis.no

Tel: 0047 93649467

## Abstract

While educational evaluation has a longstanding scientific tradition, the integration of generative artificial intelligence (GenAI) into educational technology (EdTech) introduces new measurement uncertainties concerning the relationships between computational capabilities, pedagogical behaviour and educational outcomes. An integrated measurement architecture is needed to examine whether and under what conditions superior computational performance translates into greater educational impact.

Drawing on previous work that specified five dimensions of educational impact (efficacy, effectiveness, ethics, equity and environment) and viability benchmarks for implementation, we propose a predictive evidence architecture that integrates educational AI benchmarks with conceptual alignment with the Science of Learning. Within this architecture, we articulate a simulation protocol that specifies the hypothesised relationships between distinct levels of measurement, establishes weight-of-evidence criteria for determining their respective evidential strength and specifies how these relationships can be operationalised and empirically calibrated within synthetic testbed simulations. Situated within the emerging science of simulation-based evaluation, this approach extends evaluation beyond retrospective assessments towards prospective and conditional predictions of educational impact.

The rapid proliferation of generative artificial intelligence (GenAI), and large language models (LLMs) in particular, has generated renewed interest in the science of evaluation, including the methodological foundations of benchmarking and the validity of inferences derived from benchmark performance. A fundamental limitation of these current evaluation practices is the treatment of evaluation as a secondary competitive exercise rather than as a rigorous science of measurement (Sheikhi et al., 2026). In response to recent calls for the integration of fragmented approaches to model evaluation within a coherent scientific discipline (Biecek et al., 2026), we propose a predictive evaluation model that integrates performance-based and evidence-based benchmarks within an empirically testable measurement architecture. Our proposed architecture combines pedagogical criteria grounded in the Science of Learning, multidimensional measures of educational impact and contextual viability benchmarks to generate conditional predictions of educational outcomes through predictive, synthetic testbed simulations.

## Recent progress in AI and EdTech evaluations

A constructive consequence of the intensified scrutiny of digital interventions following the COVID-19 pandemic has been the accelerated development of increasingly sophisticated methodologies for evaluating their educational value. The proliferation of AI-enabled educational technologies has further catalysed methodological innovation, expanding the evaluation landscape from static, task-specific benchmarks, such as those developed by Fab AI, to dynamic and adaptive evaluations, interactive and agentic assessments (e.g., TutorGym and EduAgentBench), human-in-the-loop approaches, and model-based evaluations (e.g., LLM-as-a-Judge). These methodological advances are moving the field beyond static assessments of computational performance towards more interactional and process-oriented forms of evaluation. However, the increasing sophistication of AI evaluation methodologies does not, in itself, resolve a fundamental measurement challenge: establishing whether, how and under what conditions computational capabilities translate into meaningful educational outcomes (Cukurova, 2025). While contemporary AI evaluation efforts predominantly focus on performance-based benchmarks, these assess the capabilities of computational systems rather than their capacity to advance human learning. Computational performance and educational impact constitute distinct objects of measurement, grounded in different epistemological and methodological traditions, and establishing the relationship between the two requires empirical investigations (Cukurova, 2025; Giannakos et al., 2025). Addressing this challenge requires a closer integration of the recent AI benchmarking and validity evaluations with the established traditions of educational measurement, learning science and impact evaluation.

The growing interest in AI evaluation has been accompanied by increasing scholarly attention to benchmarks themselves as scientific measurement instruments, including their theoretical foundations and psychometric properties (e.g. Ling et al., 2026) and capacity to predict performance in authentic contexts (Sheikhi et al., 2026). Benchmark development is also emerging as a distributed, community-driven scientific endeavour, bringing together researchers from disciplines traditionally associated with distinct evaluation traditions. A case in point is the KORA Benchmark (KORA, 2026), an independent, open-source initiative that brings together expertise in developmental psychology, education, child safety and AI research to operationalise child-specific risks into standardised criteria for evaluating AI behaviour. The Independent AI Evaluation Foundation exemplifies a system-level effort to include systematically in evaluating AI systems the perspectives of their developers and incorporate the situated knowledge of domain experts and the lived experiences of those affected by these technologies (https://www.independentevals.org/).

Such initiatives illustrate a shift from generic assessments of computational capabilities towards domain-specific benchmarks informed by scientific knowledge of human development and wellbeing. Here, the AI research community deals with questions that educational psychologists and psychometricians have investigated for decades. These include the construct validity of assessment instruments, the reliability of measurements across testing conditions, the sensitivity of instruments to contextual variation, and the extent to which performance on standardised tasks predicts outcomes in authentic settings. As such, the emerging science of AI evaluation therefore presents an opportunity not only for methodological innovation but also for interdisciplinary knowledge integration, drawing on the accumulated scientific knowledge about digital interventions in education.

## Digital intervention and EdTech Evaluations

In the evaluation of digital educational interventions, or what we refer to as the evaluation of educational technology use and implementation, a complementary methodological concern has been conceptualised in terms of the alignment between the Science of Learning and the pedagogical mechanisms operationalised within EdTech products. While construct validity in AI benchmarking concerns the extent to which benchmark scores support their intended interpretation as measures of computational capabilities, conceptual alignment in EdTech evaluation concerns the extent to which product design embodies scientifically established mechanisms of human learning.

Misalignment between scientific knowledge and commercial EdTech design has been documented across several educational domains, particularly in relation to the discrepancy between research emphasising active engagement, meaningful learner choice and agency, and the predominantly passive forms of engagement afforded by many commercial EdTech products (Hirsh-Pasek et al. 2015). Within established EdTech evaluation frameworks, considerable attention has been directed towards the empirical demonstration of efficacy of EdTech products, particularly in relation to the evidence standards stipulated by the Every Student Succeeds Act (ESSA). Comparatively less attention has been paid to the theoretical foundations of educational interventions, as reflected in ESSA's fourth evidence tier, Demonstrates a Rationale, which requires a research-informed rationale for how an intervention is expected to produce its intended outcomes.

The requirements of this evidence tier resonate with the emphasis on construct validity in AI benchmarking, insofar as both are concerned with establishing the theoretical foundations of the claims made about a technology. However, while AI benchmarking examines the alignment between measured performance and the computational capabilities that a benchmark purports to assess, conceptual alignment in EdTech evaluation examines the correspondence between scientifically established mechanisms of human learning and the pedagogical mechanisms operationalised within a product.

Just as the growing interest in AI benchmarking has been driven by concerns about the insufficient systematic validation of AI capabilities, research on EdTech evaluation has identified a paucity of systematically documented conceptual alignment between established scientific knowledge of learning and the pedagogical mechanisms embedded within commercial EdTech products (Kucirkova, Vahey, et al., 2026).

A further point of convergence between recent AI benchmarking initiatives and established EdTech evaluation efforts concerns the insufficient attention paid to the theoretical foundations of the mechanisms, such as insufficient theoretical modelling and systematic underreporting of learner-level variables and process-level mechanisms, through which technological capabilities are expected to generate educational value (Boolzen et al., 2026). This concern becomes particularly salient in the context of GenAI-enabled EdTech, where pedagogical mechanisms are not necessarily fixed design properties but may be dynamically enacted through interactions between the AI system and the learner. The importance of articulating these mechanisms is underscored by Silverman et al.’s (2025) meta-analysis of EdTech interventions for elementary literacy, which highlights substantial variation in educational outcomes and the limitations of insufficiently detailed intervention descriptions. Such findings reinforce the need for product-specific theories of change that explicitly articulate the hypothesised relationships between technological features, pedagogical mechanisms and educational outcomes. The emphasis on theories of change thus reflects a broader recognition within EdTech evaluation that establishing whether a technology works is insufficient without a theoretically grounded understanding of how, why, for whom and under what conditions its educational impact is realised.

To advance the field, the conceptual evidence base of GenAI-enabled EdTech interventions must encompass not only their intended pedagogical architecture but also an explicit specification of the mechanisms through which they are expected to influence learning and the theoretical foundations underpinning these mechanisms. Crucially, however, there is a need for an empirical foundation to establish whether, how and under what conditions these mechanisms translate into meaningful improvements in children's learning and other dimensions of educational impact. It is the methodological development of this empirical foundation that the present article seeks to advance.

## Three differences between benchmarks for GenAI and EdTech evaluations

### *Objects of measurement*

Despite being used interchangeably, benchmarks for AI and for EdTech differ in their objects of measurement and consequently, the inferences that can legitimately be derived from their respective evaluation. By way of example, consider the benchmarks developed and consolidated by Fab AI )Fab AI Data Science Team, 2026) and the educational impact and implementation viability benchmarks developed by Kucirkova and colleagues )Kucirkova et al., 2025a; 2025b).

Both initiatives respond to the fragmentation of evaluation practices in educational AI and they both seek to operationalise educationally meaningful constructs through systematic and standardised measurement approaches. However, Fab AI’s educational benchmarks primarily assess AI models and their outputs through drawing on computational evaluation, and by operationalising capabilities such as domain-specific knowledge, linguistic competence and pedagogical knowledge through structured tasks, reference answers and scoring criteria. Their predominant measurement approach is direct performance testing, whereby common tasks enable comparisons across heterogeneous AI models. The resulting performance scores support inferences concerning the extent to which an AI system demonstrates particular educationally relevant capabilities. Such measurements are particularly valuable for informing model selection, AI development and the design of educational applications.

In contrast, the EdTech evaluation benchmarks developed by Kucirkova and colleagues take as their principal objects of measurement educational products and their implementation contexts. Grounded in educational measurement, evaluation science and implementation science, these benchmarks employ multidimensional indicators, measurement rubrics and evidence tiers to assess the available evidence of educational impact and the conditions under which such impact may be realised.

AI and EdTech benchmarks increasingly serve a common decision-making purpose: both benchmarking approaches have informed initiatives supported by major philanthropic organisations, including a USD multi-million investment by the Gates Foundation, as well as efforts to guide national governments in the selection and procurement of educational technologies across the Global South. Yet, despite their convergence in application, the two approaches differ fundamentally in the inferences their measurements support.

### ***Measurement principles and validation procedures***

A second distinction between the two benchmarking traditions concerns their measurement foundations. Although AI benchmarks primarily assess computational performance rather than educational impact, both traditions draw on a common nomenclature rooted in psychometrics, including content validity, construct validity, reliability, predictive validity and cross-context applicability. This shared terminology, however, conceals important methodological differences. The meaning and application of these principles depend on the object of measurement and the nature of the inferences that the resulting scores are intended to support. Without explicit methodological differentiation, the integration of AI and EdTech benchmarks risks importing validation assumptions that are inappropriate for the constructs under investigation. A further motivation for the present study is therefore to establish the methodological conditions under which these benchmarking traditions can be integrated while preserving the integrity of their respective measurement principles and the validity of cross-level evidentiary inferences.

### ***Ethical Evidentiary Inferences***

The importance of scrutinising the evidence underlying product claims has been so far discussed in terms of the consequences of evidentiary inferences for those whose educational experiences are shaped by them (Zhao et al., 2024; Zomer et al., 2025). When computational performance is interpreted as evidence of educational value without appropriate empirical justification, the risks associated with this inference are transferred from technology developers and decision-makers to learners, educators and educational institutions. These risks extend beyond ineffective learning interventions to include opportunity costs, the reinforcement of existing educational inequalities, and the displacement of pedagogically valuable practices (Williamson, Macgilchrist & Potter, 2024). They are particularly consequential in resource-constrained educational systems, where investment in poorly evidenced technologies may divert resources from established and effective interventions (Global Education Evidence Advisory Panel, 2023). From this perspective, establishing the validity of evidentiary inferences constitutes a form of ethical accountability.

Whereas AI benchmarks establish the extent to which a computational system demonstrates particular capabilities under specified evaluation conditions, EdTech benchmarks assess the evidence of multidimensional educational impact and the contextual conditions under which such impact may be realised. The distinction is consequential: evidence of computational capability does not, in itself, constitute evidence of educational value. Yet the increasing use of AI benchmarks to inform educational investment and procurement risks obscuring this distinction, implicitly positioning computational performance as a proxy for educational quality and privileging technological capabilities over broader educational purposes (Williamson, 2024). Part of our motivation of this paper is therefore to establish the validity of this inference not merely as a methodological imperative but as an ethical prerequisite for the responsible allocation of educational resources.

## Aims and objectives

This paper aims to advance the science of EdTech evaluation by developing a multilevel measurement architecture that integrates AI benchmarking with established approaches to educational evaluation. Our three objectives are:

(1) to theoretically differentiate and methodologically integrate the distinct objects of measurement in AI and EdTech benchmarking;

(2) to articulate appropriate measurement principles and validation procedures for AI-based EdTech tools that establish the boundaries of legitimate evidentiary inferences

(3) to operationalise the proposed measurement architecture through synthetic testbeds, establishing a methodological basis for investigating predictive relationships between computational capabilities and multidimensional educational impact.

# Methodology

The methodological design of our conceptual paper comprises three complementary stages, corresponding to the three research objectives: comparative methodological analysis, theory-driven methodological synthesis and the operationalisation of the resulting architecture through synthetic testbeds.

## Integration through a comparative analysis

Drawing on established principles of educational measurement, psychometric theory and composite indicator development (see e.g. OECD & Joint Research Centre–European Commission, 2008), we methodologically compare AI and EdTech benchmarking, examining their respective objects of measurement, theoretical assumptions, operationalisation procedures and intended score interpretations. In doing so, we distinguish methodological principles that are transferable across evaluation domains from those whose applicability is contingent on the nature of the object being measured. This analytical approach is informed by the contemporary conception of validity as a property of the interpretations and uses of measurements rather than of measurement instruments themselves (Messick, 1995).

## Theory-driven methodological synthesis

Building on the comparative analysis, we employ a theory-driven methodological synthesis to develop an integrated measurement architecture for GenAI-enabled EdTech. Informed by programme theory approaches to the evaluation of complex interventions (Rogers, 2008) and argument-based approaches to validation (Kane, 2013), our synthesis involves the systematic cross-mapping of computational capabilities, pedagogical mechanisms, multidimensional educational impact indicators and contextual viability indicators. Rather than assuming linear relationships between these dimensions, we specify hypothesised pathways, potential mediating mechanisms and contextual moderators. Particular analytical attention is directed towards *inferential discontinuities*, defined here as points at which evidence generated at one level of measurement is insufficient to warrant conclusions at another. The identification of these discontinuities provides a methodological basis for specifying cross-level validation requirements and delineating the boundaries of legitimate evidentiary inference in the operationalisation of the approach.

## Simulation-based methodological operationalisation

To extend the proposed measurement architecture beyond its conceptual formulation, we draw on established methodological approaches to simulation design in medical sciences and model verification and validation in simulation studies (Morris et al., 2019; Sargent, 2013). We specify how the hypothesised cross-level relationships established through the theory-driven methodological synthesis can be operationalised within synthetic testbeds. For this purpose, we formalise the input variables, data-generating mechanisms, contextual parameters, outcome distributions and associated uncertainties. We also translate the computational benchmark measurements, assessments of pedagogical mechanisms and implementation viability indicators into a coherent simulation architecture capable of generating conditional, empirically testable predictions across the five dimensions of educational impact.

# Findings

## Integrating GenAI benchmarks with EdTech evaluation benchmarks

Whereas the educational functionality of earlier generations of EdTech was largely determined by predefined design features, GenAI-enabled technologies generate instructional content, feedback and pedagogical interactions dynamically. Their educational properties are therefore not exclusively attributable to their designed features but emerge, at least in part, through the interplay between the capabilities of the underlying AI model, the pedagogical architecture of the product, the characteristics of its users and the conditions of implementation (Bastani et al., 2025; Miao & Holmes, 2023). The temporal nature of educational technology calls for a corresponding shift in its measurement architecture, which implies moving beyond the validation of individual benchmarks towards the systematic investigation of predictive relationships between benchmarks operating at different levels of measurement.

We compare the different benchmarks in terms of their approach to psychometric evaluation. In educational AI benchmarking, content validity concerns the extent to which benchmark tasks adequately represent the domain of capability under assessment, while construct validity concerns the extent to which the resulting scores support their interpretation as indicators of particular computational capabilities. Reliability pertains to the reproducibility of scores across repeated model runs, equivalent tasks and scoring procedures. Predictive validity concerns the capacity of benchmark performance to anticipate subsequent AI behaviour in educational applications, while cross-context validation examines whether score interpretations remain meaningful and comparable across languages, curricula and educational settings (American Educational Research Association et al., 2014; Sheikhi et al., 2026).

In evidence-based EdTech benchmarking, however, these measurement principles acquire different methodological meanings. Content validity concerns the comprehensiveness and representativeness of the indicators used to characterise multidimensional educational impact and implementation viability. Construct validity concerns the defensibility of interpreting evidence ratings and composite indices as measures of evidenced educational impact or contextual viability. Reliability pertains, among other considerations, to the consistency of judgements made by independent evaluators examining the same evidence base. Predictive validity concerns the extent to which evidence and viability ratings anticipate subsequent educational outcomes and implementation success, while cross-context validation examines the applicability of these interpretations across heterogeneous educational systems (American Educational Research Association et al., 2014; OECD & Joint Research Centre–European Commission, 2008).

Conventional psychometric approaches, including measures of internal consistency such as Cronbach's alpha and reflective factor-analytic models, are premised on the assumption that multiple observed indicators reflect an underlying latent construct. Under such measurement assumptions, the covariance between indicators provides information about their capacity to represent a common underlying dimension (Bollen & Lennox, 1991). Multidimensional evaluation benchmarks, in contrast, comprise conceptually distinct dimensions that collectively characterise the educational impact of a technology and the contextual conditions associated with its implementation. For example, the UNESCO Six Pillars Framework conceptualises the digital transformation of education through six complementary dimensions: coordination and leadership, connectivity and infrastructure, cost and sustainability, capacity and culture, content and solutions, and data and evidence (UNESCO, 2024). These dimensions represent distinct but interdependent conditions for digital transformation, and there is no theoretical expectation that performance across them should exhibit strong covariance. The measurement architecture of multidimensional evaluation benchmarks is therefore more closely aligned with a formative or composite measurement logic, whereby constituent indicators collectively define the object of evaluation rather than reflect a common latent construct.

Consequently, the integration of computational performance benchmarks and evidence-based EdTech impact and viability benchmarks within a common multilevel measurement framework, cannot be just additive. Each benchmark generates a distinct form of evidence, the weight of which depends on its methodological quality, relevance and appropriateness to the evaluative question (Gough, 2007). Consequently, different benchmarks may support different, yet complementary, conclusions about the same educational technology. An integration of the benchmarks can provide a basis for examining which computational capabilities predict particular forms of pedagogical behaviour in specific EdTech tools, and how these patterns relate to educational impact. To illustrate the methodological logic of the proposed integration, we consider the evaluation of a fictional example of a GenAI-powered reading tutor.

At the computational level, educational AI benchmarks may establish whether the underlying AI system within a GenAI-powered tutor can accurately identify words that are decodable by beginning readers, demonstrate relevant linguistic knowledge or generate developmentally appropriate instructional content. For instance, the Fab AI's benchmarks of decodability, linguistic knowledge and multilingual pedagogy exemplify this level of evaluation as they specify that at the product level, the evaluative concern shifts from the possession of these capabilities to the mechanisms through which they are operationalised. Here, the relevant question is whether the reading tutor employs its computational capabilities in ways that are conceptually aligned with established scientific knowledge of reading acquisition. An AI system may, for example, demonstrate accurate knowledge of phonics without consistently applying this knowledge through pedagogically appropriate instructional sequencing, scaffolding or feedback.

At the educational impact level, the object of measurement shifts further towards the consequences of deploying these mechanisms in educational environments such as classrooms or home learning. For example, within the 5Es Framework of educational impact, this entails examining whether the tutor improves children's reading outcomes (efficacy), whether these benefits are realised under authentic implementation conditions (effectiveness), whether the technology respects children's rights and agency (ethics), how its benefits and potential harms are distributed across learner populations (equity), and the environmental consequences associated with its deployment (environment) (Kucirkova et al., 2025).

In addition, the computational and impact benchmarks need to be connected at the implementation level, which assesses whether the educational value associated with the reading tutor can be realised within a particular educational system. According to the EdTech Viability Benchmark, there are four types of implementation, or viability, considerations to be made - the human, economic, technical and institutional resources (Kucirkova, Kardiakou, et al., 2026).

The computational performance, the educational impact and the viability benchmark are four levels that represent distinct but interconnected objects of measurement, as outlined in Figure 1. Each provides insight into a different evidentiary layer, with different questions that can be answered by each and inferences that can be drawn from that.

According to this integration, an evaluation progresses from the assessment of computational capabilities (Level 1) to their conceptual alignment with established principles of human learning (Level 2), the empirical investigation of multidimensional educational impact (Level 3) through empirical studies and the examination of contextual implementation viability (Level 4). Each level constitutes a distinct object of measurement, addresses a different evaluative question and supports a different type of evidentiary inference. Their integration provides a methodological foundation for investigating whether, how and under what conditions computational capabilities translate into educational value.

*Figure 1: Four-level architecture of the different evaluation benchmarks*

| | | |
| --- | --- | --- |
| **Level 1** | **Performance-level AI**<br>Measurement of computational capability | Can the AI accurately identify whether words are decodable by beginning readers? |
| **Level 2** | **Conceptual alignment**<br>Evaluation of pedagogical design | Does the reading tutor use this capability in ways consistent with the Science of Reading? |
| **Level 3** | **Empirical investigation**<br>Measurement of evidenced educational impact | Does the tutor improve children’s reading, with evidence of responsible, equitable and environmentally sustainable provision? |
| **Level 4** | **Viability examination**<br>Measurement of implementation conditions | Can the tutor deliver its intended educational value within a particular school system, given its resources, infrastructure and human capacity? |

## An integrated measurement architecture

The integration of educational AI benchmarking and evidence-based EdTech benchmarking requires a theoretical account of the relationships between their distinct objects of measurement and the conditions under which evidence generated at one level can legitimately inform inferences at another.

Guided by the architecture of complex and complicated interventions (see Rogers, 2008), we position computational capabilities as potential antecedents of educational impact, product-level mechanisms as potential mediators, and implementation viability as a set of contextual predictors, moderators and constraints. Computational capabilities may translate into multidimensional educational value through their pedagogical enactment under particular conditions of implementation, and this impact is neither necessarily linear nor unidirectional; multiple influences from for example a specific contextual conditions that influence that the edtech tool will not work because it requires higher wifi capacity that is not existent in the school in which case the projected impact from the tool cannot be realised because of this infrastructural viability hindrance.

Drawing on programme theory approaches to the evaluation of complicated and complex interventions (Rogers, 2008), we conceptualise computational capabilities as potential antecedents of educational impact, product-level mechanisms as potential mediators, and implementation viability as a set of contextual predictors, moderators and constraints. The translation of computational capabilities into multidimensional educational value is thus understood as a contingent process, shaped by the interplay between pedagogical mechanisms and implementation conditions. The relationships between these dimensions are neither necessarily linear nor unidirectional, and contextual conditions may attenuate, amplify or preclude the realisation of educational impact altogether. For instance, an EdTech product with demonstrated computational capabilities and strong pedagogical alignment may fail to deliver its anticipated educational benefits in a school where insufficient internet connectivity prevents the intended pedagogical mechanisms from being consistently enacted. In this instance, infrastructural viability operates not merely as a moderator of educational impact but as a necessary enabling condition for its realisation. The proposed architecture thus accounts for both the mechanisms through which educational impact is expected to emerge and the contextual conditions that enable or constrain its materialisation.

Drawing on Kane’s (2013) argument-based approach to validation, we propose that each transition within the measurement architecture requires distinct evidentiary warrants: from computational capability to pedagogical behaviour, from pedagogical behaviour to educational impact, and from impact established under specified conditions to its realisation across diverse implementation contexts. Making these inferential transitions explicit enables us to identify where existing evidence supports a prediction and where additional evidence is required to substantiate it. This brings the notion of evidentiary confidence to the centre of the proposed architecture. Drawing on Gough’s (2007) weight of evidence approach, we distinguish the magnitude of predicted educational impact from the degree of confidence that can reasonably be placed in that prediction, given the quality and relevance of the underlying evidence and the validity of the assumptions connecting the different measurement levels. Establishing these evidentiary warrants serves both a methodological and an ethical purpose. From a methodological perspective, communicating the confidence associated with a prediction enables decision-makers to make more informed judgements about educational investment and procurement. From an ethical perspective, it ensures that consequential decisions affecting children’s educational experiences and opportunities are informed not only by the anticipated benefits of a technology but also by an explicit acknowledgement of the limitations and uncertainties of the evidence supporting those benefits.

The theoretical integration proposed here is particularly pertinent to educational technologies in which GenAI directly shapes the mechanisms through which educational impact is expected to emerge. These include the generation of instructional content, personalised feedback, adaptive learning pathways, conversational tutoring, automated assessment and teacher-facing instructional recommendations (Miao & Holmes, 2023). In such interventions, the computational capabilities of the underlying AI system are not merely technical properties of the product but integral components of its theory of change. Their contribution to educational impact, however, depends on how these capabilities are operationalised through pedagogical mechanisms and enacted under particular implementation conditions. It is the relationships between these individual components, and not their individual measurements in isolation, that constitute the central object of investigation in the proposed architecture.

## Operationalisation of the multilevel measurement architecture

On the basis of this theoretical synthesis, we distinguish four interconnected levels of measurement: computational performance, product design and pedagogical behaviour, multidimensional educational impact and contextual implementation viability. Each level constitutes a distinct object of measurement, necessitates corresponding evaluation instruments and supports a particular class of evidentiary inference. Their integration preserves these methodological distinctions while establishing a common architecture for investigating cross-level predictive relationships. The following sections specify the theoretical foundations, measurement requirements and evaluative procedures associated with each level.

Figure 2 captures the integrated architecture at individual level. The dashed arrows represent contextual inputs and empirical calibration.

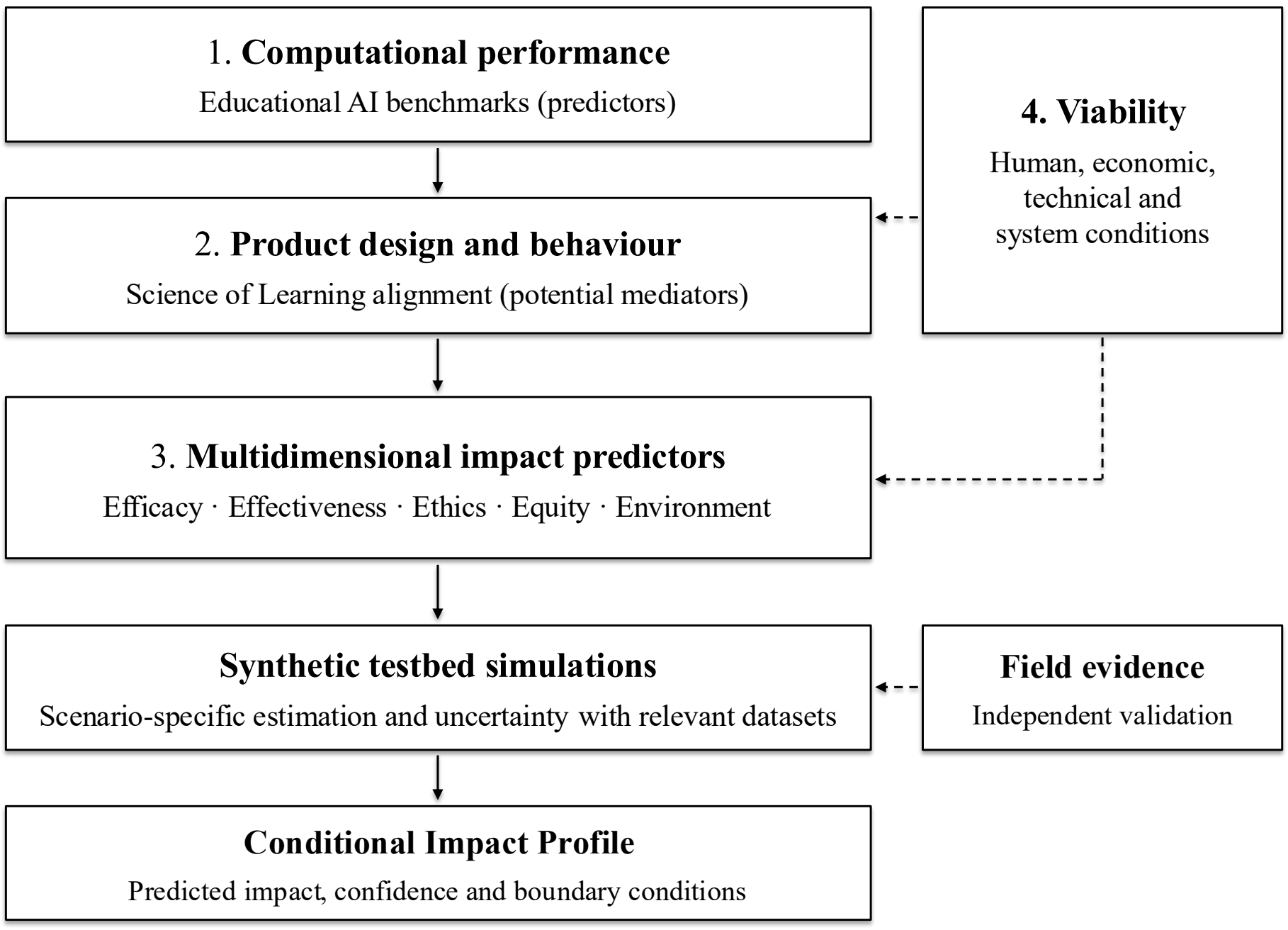

## Level 1: Computational performance

The first level concerns the measurement of the educationally relevant capabilities of the underlying AI system, and provide a methodological starting point for selecting relevant computational indicators.

Depending on the educational function of the product, these indicators may include:

- Domain-specific knowledge and content accuracy;
- Pedagogical knowledge and instructional reasoning;
- Linguistic and multilingual competence;
- Contextual understanding and adaptability;
- Knowledge of inclusive and differentiated pedagogical approaches;
- Safety, reliability and uncertainty calibration;
- Computational efficiency and resource consumption.

The selection of benchmarks should be informed by the product's theory of change, which identifies computational capabilities that are necessary for the operation of the intended educational mechanisms.

For example, the evaluation of a GenAI-enabled early literacy intervention may require benchmarks of phonological and linguistic knowledge, decodability, age-appropriate language generation and pedagogical feedback, while a mathematics tutoring application may require benchmarks of mathematical reasoning, error diagnosis and instructional scaffolding. As explained by the Fab AI’s benchmarks team et al., (2025), such benchmarks are used to assess computational performance at two levels: the underlying foundation model and the configured AI system embedded within the educational product. The two-layer set-up allows for fine-tuning, retrieval-augmented generation, system prompts, knowledge bases, guardrails and other architectural components that may substantially alter the educational behaviour of the underlying model.

In terms of measures at the computational level, any evaluation should incorporate repeated measurements across equivalent and systematically varied inputs. Performance distributions, error patterns and variability should be reported alongside aggregate benchmark scores (Sheikhi et al., 2026). These measurements can reveal the quality of predictor variables within the integrated simulation architecture but they do not, in themselves, constitute evidence of educational impact.

## Level 2: Product design, behaviour and conceptual alignment

The second level concerns the mechanisms through which computational capabilities are operationalised within the educational product.

The primary evaluative concern at this level is conceptual alignment between established scientific knowledge of human learning and the pedagogical mechanisms embedded within the technology. This extends existing approaches to Science of Learning-informed EdTech evaluation by examining not only predefined design features but also dynamically generated educational interactions (see Kucirkova, Vahey & Dockterman, 2026).

As specified in the What Works Clearinghouse ESSA IV guidelines, measurements at this level should distinguish between the intended pedagogical architecture of the product and its observed pedagogical behaviour. The former concerns the educational principles, design specifications and theory of change articulated by the developer. The latter concerns the extent to which these principles are consistently enacted during interactions with learners. Relevant measurements may include the appropriateness of instructional scaffolding, the timing and specificity of feedback, the management of cognitive load, opportunities for retrieval practice, the sequencing of learning activities, support for metacognition and self-regulation or the preservation of learner agency (UNESCO Science of Learning Alliance, 2026).

The benefit of such a learning sciences-informed approach is that it more specifically reveals the opportunities and limitations of specific GenAI models and their learning effects. For example, in a large-scale field experiment in a high school, Bastani et al. (2025) showed that AI-based tutoring improved performance during practice sessions, but only if it was accompanied with carefully designed safeguards, such as asking the AI tutor to provide teacher-designed hints and not giving away answers.

## Level 3: Multidimensional educational impact

The third level retains the five impact domains established through the 5Es Framework: efficacy, effectiveness, ethics, equity and environment (Kucirkova et al., 2025; Kucirkova, Uppstad, et al., 2026) and extends their application to GenAI-enabled technologies by explicitly examining how computational capabilities and product-level mechanisms relate to each impact domain. This requires the operationalisation of distinct measurement pathways for each “E” domain, as well as an investigation of cross-dimensional relationships and potential trade-offs.

A central methodological distinction is made between the measurement of educational outcomes and the assessment of the strength of the evidence supporting those outcomes, drawing on the EdTech Evidence Evaluation Routine (EVER; Kucirkova et al., 2023), which informed the development of the multidimensional impact benchmarking approach advanced by Kucirkova et al. (2026). Within EVER, methodological quality, outcome strength and predictive value, generalisability, and ethics and transparency constitute complementary quality assurance criteria applicable across conceptual, qualitative, quantitative and validation research. The underlying principle is one of methodological plurality, whereby the strength of evidence is determined not by a predetermined hierarchy of research methods but by the appropriateness and rigour of the methods employed to address a particular evaluative question. Extending this principle to the proposed measurement architecture, the magnitude of predicted educational impact is assessed separately from the evidentiary confidence warranted by the measurements and inferential assumptions underpinning that prediction. Consequently, a substantial predicted educational benefit supported by limited evidence is distinguishable from a more modest benefit supported by a robust and methodologically diverse evidence base. This focus on weight of evidence is central to the architecture’s ability to predict impact to different levels of certainty (or confidence).

## Level 4: Contextual implementation viability

The fourth level concerns the human, economic, technical and systemic conditions under which the intended educational value of a GenAI-enabled technology may be realised.

The EdTech Viability Index provides the methodological foundation for representing these contextual conditions according to four types of viability: 1, technical viabilit: the extent to which the technological infrastructure, connectivity, devices and technical support enable reliable operation and adaptation to changing implementation requirements; 2, economic viability: the extent to which the financial resources required for adoption, implementation, maintenance and scaling are sustainable and proportionate to the anticipated educational benefits; 3, human viability: the extent to which educators, learners, institutional leaders and other stakeholders possess the competencies, preparedness and support necessary for effective adoption and sustained use and 4, system viability: the extent to which institutional and educational systems provide the strategic, organisational, regulatory and governance conditions necessary to support coordinated and sustainable implementation (Kucirkova et al., 2026).

These conditions may influence all five impact domains, rather than exclusively moderating educational effectiveness. For instance, limited connectivity may reduce learning opportunities and exacerbate inequities, insufficient institutional oversight may increase ethical risks, and energy-intensive infrastructure may affect environmental sustainability. Within the simulated data architecture, the viability indicators may operate as contextual predictors, moderators or constraints, depending on the hypothesised relationship being examined for overall educational impact.

Importantly, educational impact is conceptualised within this approach as a multidimensional construct that requires the joint and proportionate consideration of all five impact domains. Rather than treating conceptually distinct dimensions, such as efficacy and environmental sustainability, as directly commensurable quantities, the Multiple EdTech Impact Index (Kucirkova et al., 2025) employs a proportional aggregation procedure that accounts for the evidentiary maturity of the technology across the respective impact domains. The resulting composite index thus represents an integrated assessment of the technology's evidenced impact, in which each dimension is considered in relation to the others and to the overall maturity of the intervention's evidence base. This approach preserves the conceptual distinctiveness of the five Es while enabling a holistic assessment of educational value that is not disproportionately driven by evidence in any single impact domain, see Figure 3.

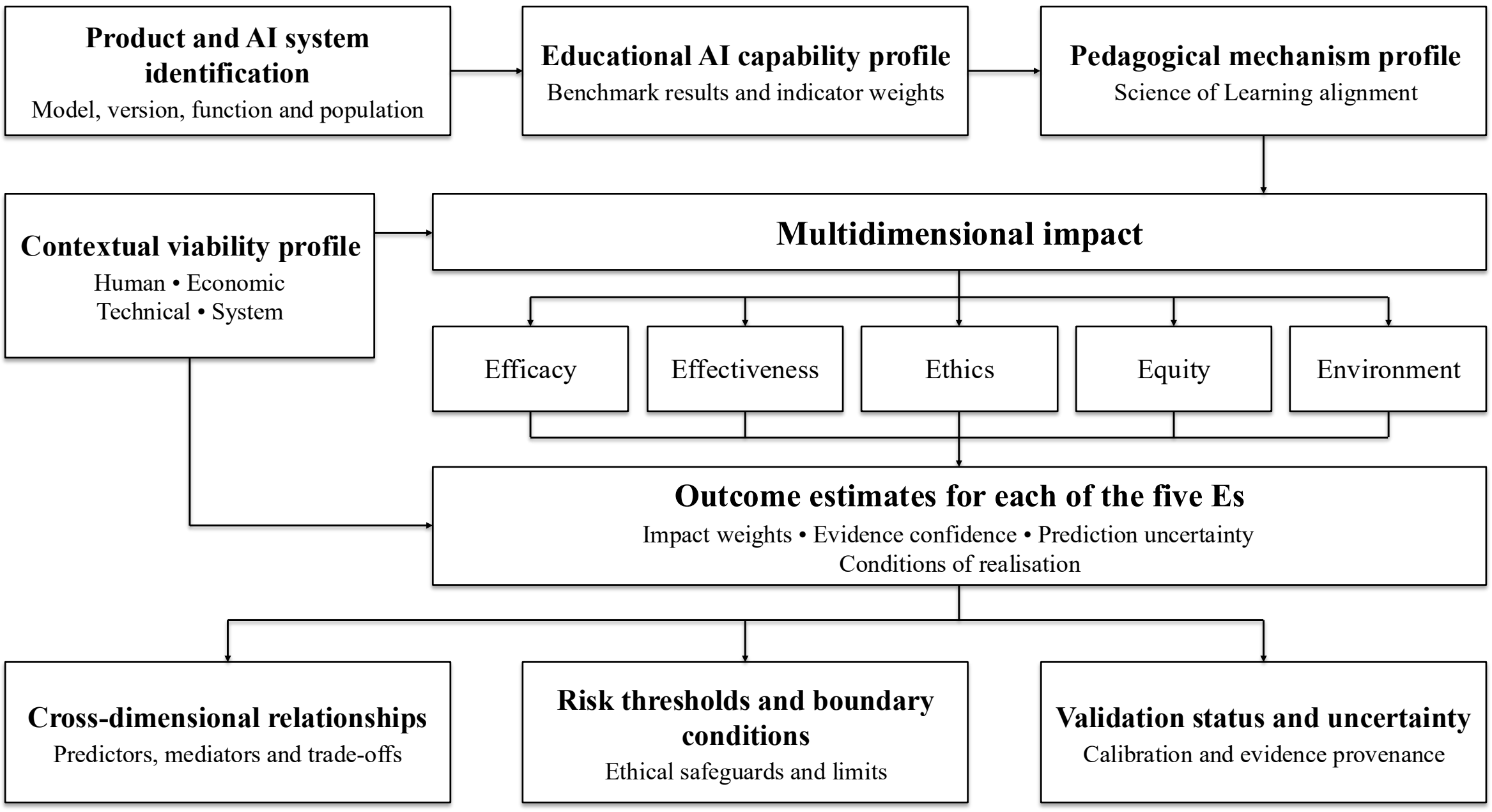

Figure 3. Illustrative theoretical mapping of computational capabilities against the five dimensions of educational impact. The classifications represent hypothesised predictive relevance rather than empirically established associations, effect sizes or simulation weights.

The initial mapping should be informed by existing computational benchmarks, relevant Science of Learning research, the product's theory of change and expert elicitation. The inclusion of a relationship within the matrix should be accompanied by an explicit theoretical justification (Kucirkova, Vahey, et al., 2026).

The matrix should subsequently be refined through empirical calibration. Where sufficient evidence is available, hypothesised relationships may be replaced by estimated associations, effect sizes, uncertainty intervals and contextual moderation parameters.

The objective is to establish which computational measurements possess predictive validity for particular educational outcomes, which relationships are mediated by product design and which computational indicators provide limited or redundant information about educational impact.

## Applying the architecture to synthetic testbeds

This section outlines how the proposed architecture gets operationalised in a sequential evaluation and simulation approach of educational impact. We use synthetic testbeds as an illustrative methodological application because they provide a controlled environment in which computational capabilities, pedagogical mechanisms and contextual implementation conditions can be systematically varied and their hypothesised relationships examined. Their methodological value lies in enabling the prospective investigation of educational impact across different configurations of technological features, learner characteristics and implementation scenarios, including conditions that may be difficult or costly to investigate through conventional field studies.

## Conditional Impact Profiles

The principal output of synthetic testbed simulations within the proposed measurement architecture is what we term a Conditional Impact Profile (CIP). The profile provides a structured representation of the simulation results, integrating measurements obtained across the four levels of the architecture and specifying the conditions under which the anticipated educational impact may be realised.

For educational technologies with a substantive GenAI component, the profile documents the computational performance of the underlying AI system, the pedagogical mechanisms through which its capabilities are operationalised, the predicted impact across all five Es, and the contextual implementation conditions on which these predictions are contingent. Importantly, the profile distinguishes the magnitude of predicted impact from the evidentiary confidence warranted by the underlying measurements, modelling assumptions and empirical calibration.

The designation conditional reflects the theoretical foundations of the proposed architecture: educational impact is not an inherent or stable property of a technological product but is contingent on the interplay between its computational capabilities, pedagogical mechanisms and implementation context. In GenAI-enabled technologies, this conditionality extends to the particular configuration and version of the underlying AI system, necessitating transparent documentation of the technical conditions under which the evaluation was conducted (Mitchell et al., 2019).

## Methodological conditions of Conditional Impact Profiles

The methodological integrity of Conditional Impact Profiles rests on several interrelated conditions. The first concerns the epistemic distinction between demonstrated, predicted and unknown impact. Demonstrated impact refers to educational outcomes substantiated through appropriately designed empirical research, whereas predicted impact constitutes conditional estimates generated through synthetic testbeds, informed by available empirical evidence, computational measurements and explicitly specified modelling assumptions. Unknown impact characterises domains for which the available evidence or modelling infrastructure does not permit defensible estimates. Maintaining these distinctions within the Profiles is essential to ensure that simulated outcomes are not afforded the same evidentiary status as empirically established findings, and that the absence of evidence is not conflated with evidence of absence of impact.

A second methodological condition concerns the multidimensional and potentially non-compensatory nature of educational impact. The conditional impact profiles recognise that educational technologies may perform differently across impact domains and that these differences may involve consequential trade-offs. For instance, a technology associated with substantial predicted learning gains may also entail considerable environmental resource requirements, whereas another technology may yield more modest average learning gains but a more equitable distribution of benefits across learner populations. The outputs from the simulations should make explicit the relative weighting of impact dimensions, the confidence associated with individual estimates and the contextual conditions under which particular trade-offs arise. Furthermore, the aggregation of impact estimates should be subject to non-compensatory constraints, such that failure to satisfy minimum ethical or safety requirements cannot be offset by favourable predictions in other domains.

A third methodological condition concerns the temporal and configurational specificity of predictive inferences. Given the evolving nature of GenAI systems, each conditional impact profile should be associated with an explicitly documented configuration of the educational product, its underlying computational components and the anticipated conditions of implementation. Modifications to foundation models, system prompts, fine-tuning procedures, knowledge bases, guardrails or pedagogical architecture may alter not only computational performance but also the mechanisms through which educational outcomes are produced. Consequently, the continued applicability of these predictions is contingent upon the stability of the product characteristics and contextual assumptions underpinning its estimates. Substantive modifications should trigger proportionate re-evaluation, with the scope of renewed assessment determined by the nature of the modification and its anticipated implications for the relevant impact dimensions.

# Discussion

Our paper extends the science of educational technology measurement in several respects.

First, it introduces a multilevel conception of benchmarking that distinguishes computational capability, pedagogical mechanisms, multidimensional educational impact and contextual implementation viability, and it provides a methodological architecture for examining their interrelationships.

Second, it extends the conventional emphasis on the validity of individual measurement instruments to the investigation of cross-level predictive validity. The central concern is not only whether computational benchmarks adequately measure the capabilities they purport to measure, but also whether measurements of these capabilities provide meaningful predictions of educational outcomes.

Third, it distinguishes psychometric validation from the evaluation of conceptual alignment. Psychometric validation concerns the properties of instruments used to measure computational capabilities or human learning outcomes, whereas conceptual alignment concerns the theoretical relationships between established scientific knowledge of learning and the educational mechanisms operationalised within technological products.

Fourth, the proposed architecture introduces a multidimensional conception of predictive validity that extends beyond learning outcomes to encompass ethical consequences, the distribution of educational benefits and harms, and environmental sustainability.

Finally, by integrating synthetic testbeds with empirical calibration and contextual viability assessments with a Conditional Impact Profile, our paper provides a methodological foundation for examining educational impact prospectively while retaining an explicit distinction between predicted and empirically demonstrated outcomes in a clear, reproducible format.

The proposed approach thus shifts the purpose of educational AI benchmarking from the measurement and optimisation of computational performance in isolation towards the investigation of the conditions under which computational capabilities generate multidimensional educational value. This shift has both ethical and economic implications. By making explicit the evidentiary foundations, contextual dependencies and uncertainties associated with anticipated educational impact, the proposed architecture provides a more defensible basis for strategic investment and procurement decisions. This is particularly consequential in resource-constrained educational systems, where investment in technologies whose educational value is poor, or merely assumed rather than empirically substantiated, may divert scarce resources from interventions with stronger evidence of impact.

## Study limitations

Although this paper adopts GenAI and EdTech as broad umbrella terms, the proposed measurement architecture has been developed primarily with reference to teaching and learning technologies for K12 and Higher Education. Its applicability should therefore be considered in relation to both the educational sector and the functional significance of GenAI within a given product. Technologies in which GenAI is used exclusively for peripheral administrative or ancillary functions may not warrant the same extent of computational and pedagogical evaluation as those in which GenAI is integral to the educational intervention.

The Conditional Impact Profile constitutes the integrative output of the proposed measurement and simulation architecture, translating its theoretical and methodological foundations into a format that supports the interpretation of predicted educational impact without conflating simulated outcomes with empirically demonstrated effects. The Profiles need to be used with the caveat that such inferences remain provisional and subject to revision as empirical evidence accumulates, computational systems evolve and implementation contexts change. To take this work further we recommend interdisciplinary scholarship that advances the methodological foundations of prospective EdTech evaluation with such comparable Profiles.

Our conceptualisation is a significant methodological advancement in the science of EdTech evaluation, moving beyond the development of discrete evaluation frameworks towards an integrated, empirically testable measurement architecture that connects computational performance, pedagogical quality, educational impact and implementation viability. Its greatest potential lies in addressing the ethical imperative of evidence-informed evaluation which, we believe, is inseparable from the economic imperative of directing limited educational resources towards interventions with the greatest substantiated potential to benefit learners.